\documentclass[letterpaper]{article}
\usepackage{aaai2027}
\usepackage[hyphens]{url}
\usepackage{graphicx}
\usepackage{natbib}
\usepackage{caption}
\usepackage{amsmath}
\usepackage{amssymb}
\usepackage{amsthm}
\newtheorem{proposition}{Proposition}
\usepackage{booktabs}
\usepackage{algorithm}
\usepackage{algorithmic}

\usepackage{xcolor}
\usepackage{subcaption}
\usepackage{multirow}
\usepackage{framed}
\definecolor{shadecolor}{gray}{0.93}
\newcommand{\method}{ECOS}

\title{ECOS: Exploration-Calibrated On-Policy Self-Distillation}
\author{
  Chengxiang Huang\textsuperscript{\rm 1}\thanks{Work done as an intern at Alibaba.},
  Haopeng Zhang\textsuperscript{\rm 1},
  Rui Dai\textsuperscript{\rm 1}\thanks{Project leader.},\\
  Kaikui Liu\textsuperscript{\rm 1},
  Xiangxiang Chu\textsuperscript{\rm 1}\thanks{Corresponding authors.},
  Piotr Koniusz\textsuperscript{\rm 2,3}\footnotemark[3]
}
\affiliations{
  \textsuperscript{\rm 1}Amap Alibaba\quad
  \textsuperscript{\rm 2}University of New South Wales\quad
  \textsuperscript{\rm 3}CSIRO
}

\begin{document}
\maketitle

\begin{abstract}
On-policy self-distillation (OPSD) provides dense token-level supervision on a student's own trajectories.
Reward extrapolation strengthens this supervision by amplifying teacher--student log-probability gaps, producing more discriminative targets that can improve student learning.
However, we observe that training with extrapolated targets can be highly unstable across random seeds, with some runs collapsing within only a few training steps.
Further analysis reveals a consistent signature of these failures: the entropy of the student's generation drops abruptly, sampling becomes nearly deterministic, and the model produces short, degenerate outputs.
To mitigate this instability, we introduce \textbf{E}xploration-\textbf{C}alibrated \textbf{O}n-policy \textbf{S}elf-distillation (ECOS).
ECOS estimates each extrapolated target's effect on generation entropy, preserves targets whose entropy reduction remains consistent with the teacher, and recalibrates those that would reduce entropy too aggressively.
Experiments across fifteen task--scale settings show that ECOS achieves superior task performance with improved cross-seed stability.
\end{abstract}

\section{Introduction}

Unlike RL with completion-level rewards \cite{chu2026gpg}, on-policy self-distillation (OPSD) trains a student on its own sampled trajectories, while a teacher with access to the verified answer provides next-token log probabilities along the same prefixes generated by the student \cite{agarwal2024gkd,gu2024minillm,zhao2026opsd}.
Reward extrapolation strengthens this supervision by amplifying the log-probability gap between the teacher and the student.
Extending it to OPSD results in ExOPSD \cite{yang2026gopd}, which improves the performance of the student model.

\begin{figure}[t!]
  \centering
  \begin{subfigure}{0.46\linewidth}
    \includegraphics[width=\linewidth,trim=4bp 6bp 4bp 4bp,clip]{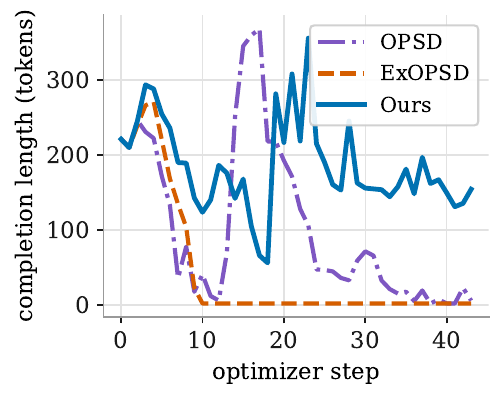}
    \caption{Completion length.}
    \label{fig:obs-length}
  \end{subfigure}\hfill
  \begin{subfigure}{0.46\linewidth}
    \includegraphics[width=\linewidth,trim=2bp 6bp 4bp 4bp,clip]{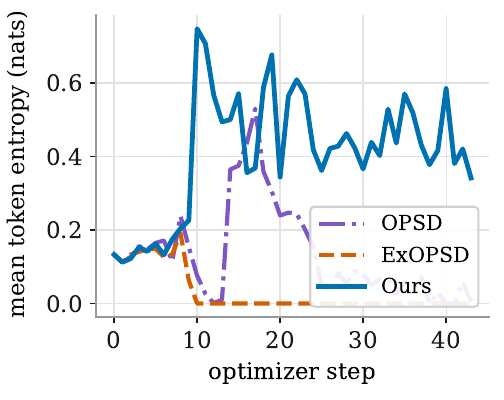}
    \caption{Mean token entropy.}
    \label{fig:obs-entropy}
  \end{subfigure}
  \caption{Training dynamics on Physics with Qwen3-1.7B. (a) Completion length. (b) Mean token entropy. Purple denotes OPSD, orange denotes ExOPSD, and blue denotes \method{}.}
  \label{fig:motivation}
\end{figure}

However, we observe that ExOPSD can become unstable during training.
To investigate this instability, we conduct an observational experiment with Qwen3-1.7B \cite{yang2025qwen3} on the Physics subset of SciKnowEval \cite{feng2024sciknoweval}, comparing the training dynamics of OPSD and ExOPSD.
Figure~\ref{fig:motivation} shows that OPSD fluctuates without collapse, whereas ExOPSD exhibits an early joint drop in completion length and entropy, both remaining near zero thereafter. We call this \emph{exploration collapse}.

The joint drop in completion length and entropy suggests that the instability of ExOPSD is accompanied by a rapid loss of exploration.
To connect this observation to reward extrapolation, let $\mathbf p_t$ and $\mathbf p_t^{\mathrm T}$ denote the student's and teacher's next-token distributions on the same student-generated prefix.
Following reward extrapolation \cite{yang2026gopd}, ExOPSD constructs the normalized target $\mathbf q_t^{\mathrm{ext}}$ as
\begin{equation}
  \mathbf q_t^{\mathrm{ext}}
  =
  \operatorname{softmax}
  \left(
    \log \mathbf p_t^{\mathrm T}
    +
    \omega
    \left(
      \log \mathbf p_t^{\mathrm T}-\log \mathbf p_t
    \right)
  \right).
  \label{eq:ext-target}
\end{equation}
Here, the logarithm is applied elementwise, the softmax normalizes over the vocabulary, and $\omega\geq 0$ controls the extrapolation strength.
When $\omega=0$, the target reduces to the ordinary teacher distribution $\mathbf p_t^{\mathrm T}$.
Increasing $\omega$ amplifies the token-wise log-probability gap between the teacher and the student, shifting the target further in the direction favored by the teacher.

Equation~\ref{eq:ext-target} explains how the extrapolated target is constructed, but the log-probability gap alone does not tell us how learning from this target will affect the student's generation.
We therefore examine entropy, which measures how concentrated the student's generation distribution is.
As entropy approaches zero, sampling becomes nearly deterministic, indicating a loss of exploration.
Similar entropy collapse has been identified as an important source of instability in language-model reasoning and reinforcement learning \cite{cui2025entropy,hao2025steer,xu2026opefo}.

The current entropy only describes how much exploration remains.
To control reward extrapolation during training, we need to predict how each candidate target will change it.
We use \emph{entropy flux} for this purpose.
Entropy flux estimates the change in the student's completion entropy induced by a small training update toward a candidate target.
A more negative flux indicates a stronger predicted reduction in exploration.
We consider entropy at the completion level because an update at the current token can also affect subsequent prefixes and termination behavior \cite{huang2026autoregressive,newman2020eos}.

Not every entropy reduction is harmful, since ordinary teacher supervision may appropriately increase the student's confidence.
We therefore use the entropy flux induced by the ordinary teacher target as a reference.
Based on this principle, we propose \textbf{E}xploration-\textbf{C}alibrated \textbf{O}n-policy \textbf{S}elf-distillation (ECOS).
For each sampled completion, ECOS compares the entropy flux of the extrapolated target against the teacher-derived reference.
It preserves acceptable targets and recalibrates those predicted to reduce exploration too aggressively.
As shown by the blue curves in Figure~\ref{fig:motivation}, \method{} maintains stable completion length and entropy throughout training in the same setting where ExOPSD exhibits exploration collapse.

Our contributions are threefold:
\begin{itemize}
  \item[\textbf{(i)}] We identify \emph{exploration collapse} in reward-extrapolated OPSD. Through an observational study, we show that failed runs share a consistent signature: generation entropy and completion length drop abruptly, after which sampling becomes nearly deterministic and the model produces short, degenerate outputs.
  \item[\textbf{(ii)}] We introduce \method{}, which uses entropy flux to predict how training on each extrapolated target will change completion entropy and calibrates the target using an extrapolation-adjusted budget derived from the ordinary teacher target. Under the entropy-flux approximation, \method{} leaves acceptable targets unchanged and guarantees a feasible recalibration for violating targets.
  \item[\textbf{(iii)}] Experiments across fifteen task--scale settings show that \method{} achieves the highest average accuracy at every model scale while improving stability across random seeds compared with ExOPSD.
\end{itemize}

\section{Related Work}

\paragraph{Knowledge distillation for language models.}
Knowledge distillation transfers a teacher's output distribution to a student \cite{hinton2015distilling,kim2016sequence}.
For language models, on-policy variants train the student on its own sampled sequences to remove the mismatch between training and generation \cite{agarwal2024gkd,gu2024minillm}.
Inter-position distillation transfers knowledge across context positions \cite{wang2025position}; OPSD removes the external teacher: the model itself, given the verified answer, rescores the prefixes it sampled without the answer \cite{zhao2026opsd}, and ExOPSD strengthens the resulting supervision with reward extrapolation \cite{yang2026gopd}.
A parallel line improves the reliability of such privileged supervision by regularizing drift, contrasting hints, adapting to target reachability, filtering unreliable examples, purifying long chain-of-thought targets, reformulating the target in logit space, matching truncated teacher support, or relaxing strict imitation \cite{luo2026stableopd,pan2026rlcsd,zhang2026aropd,li2026srpo,shen2026purified,li2026rethinkingopd,jang2026veto,fu2026revisitingopd,ko2026reopold}.
Our work stays within this framework and asks a different question: whether the extrapolated target formed at each step is predicted to respect a teacher-relative entropy budget.

\paragraph{Entropy collapse in language-model training.}
Maintaining entropy is a classical way of keeping policies exploratory in reinforcement learning \cite{ziebart2008maximum,haarnoja2018sac}.
In language-model reasoning, entropy collapse has been identified as a central failure mode and traced to the covariance between token log-probabilities and advantages \cite{cui2025entropy}.
Existing remedies reweight tokens by their entropy effect \cite{hao2025steer,xu2026opefo}, derive state-wise update controls \cite{petrenko2026entropy}, impose output-entropy thresholds \cite{kang2025era}, select divergences by teacher uncertainty in on-policy distillation \cite{jin2026eopd}, or combine adaptive curricula with sparse KL and adaptive references \cite{li2026adacurl}.
While these remedies act on sampling, the loss, or the update rule, \method{} calibrates the training target itself before any update is taken.
Our completion-level statistic builds on causal-entropy policy gradients and autoregressive entropy decompositions \cite{kang2018pofd,huang2026autoregressive}, together with the role of end-of-sequence probabilities in shaping generation length \cite{newman2020eos}.

\paragraph{KL-constrained policy updates.}
Constraining an update in KL divergence is a classical tool of policy search \cite{peters2010reps,schulman2015trpo,achiam2017cpo}, and its exponential-tilt solution underlies our minimal repair; a related projection removes harmful components from strong guidance in diffusion-model inference \cite{sadat2025apg}, while another attenuates gradient components aligned with a dominant subspace of recent gradients in continual multimodal learning \cite{huang2026concentrated}.
\method{} applies this machinery to a new object: a dense, per-trajectory distillation target constrained by a teacher-relative entropy budget.

\section{Problem Setup}

\noindent\textbf{Student and Privileged Teacher.}
Let $x$ be a problem with verified answer $a$.
The student $p_\theta$ samples a completion
$y=(y_1,\ldots,y_T)\sim p_\theta(\cdot\mid x)$.
The teacher $p_{\bar\theta}$ has the same architecture, with parameters
$\bar\theta$ updated as an exponential moving average of the student.
Instead of generating a separate completion, the teacher evaluates the
student-generated prefixes while additionally conditioning on $a$:
\begin{equation}
  p_t(v)=p_\theta(v\mid x,y_{<t}),\quad
  p_t^{\mathrm T}(v)=p_{\bar\theta}(v\mid x,a,y_{<t}),
  \label{eq:student-teacher}
\end{equation}
where $v\in\mathcal V$ is a vocabulary token.
Thus, the student determines the trajectory, while the privileged teacher
provides answer-aware token distributions along the same trajectory.

\noindent\textbf{On-Policy Self-Distillation and Reward Extrapolation.}
At each supervised position $t\in\mathcal M(y)$, the student learns from a target distribution $\mathbf q_t$ through the forward-KL objective
\begin{equation}
  \mathcal L_{\mathrm{FKL}}(\mathbf q,\theta)
  =
  \frac{1}{|\mathcal M(y)|}
  \sum_{t\in\mathcal M(y)}
  D_{\mathrm{KL}}\!\left(\mathbf q_t\,\|\,\mathbf p_t\right),
  \label{eq:fkl}
\end{equation}
where $\mathbf p_t,\mathbf q_t\in\Delta_{\mathcal V}$ are distributions over
$\mathcal V$, and $\Delta_{\mathcal V}$ denotes the corresponding probability simplex.
In OPSD, the target is the teacher distribution,
$\mathbf q_t=\mathbf p_t^{\mathrm T}$.

ExOPSD \cite{yang2026gopd} strengthens OPSD supervision using the
reward-extrapolated target $\mathbf q_t^{\mathrm{ext}}$ defined in
Eq.~\ref{eq:ext-target}.
It sets $\mathbf q_t=\mathbf q_t^{\mathrm{ext}}$ in Eq.~\ref{eq:fkl}.
When $\omega=0$, ExOPSD reduces to OPSD.
For $\omega>0$, it amplifies the teacher--student log-probability gap.
Both OPSD and ExOPSD optimize Eq.~\ref{eq:fkl}.
They differ only in their target distributions.

The extrapolation rule specifies how the target is constructed, but it does
not indicate how training on that target will change the student's
autoregressive generation.
This target-induced change is the quantity that \method{} estimates and
controls.

\section{Method}

\begin{figure*}[t!]
  \centering
  \includegraphics[width=0.84\textwidth,trim=18bp 18bp 18bp 8bp,clip]{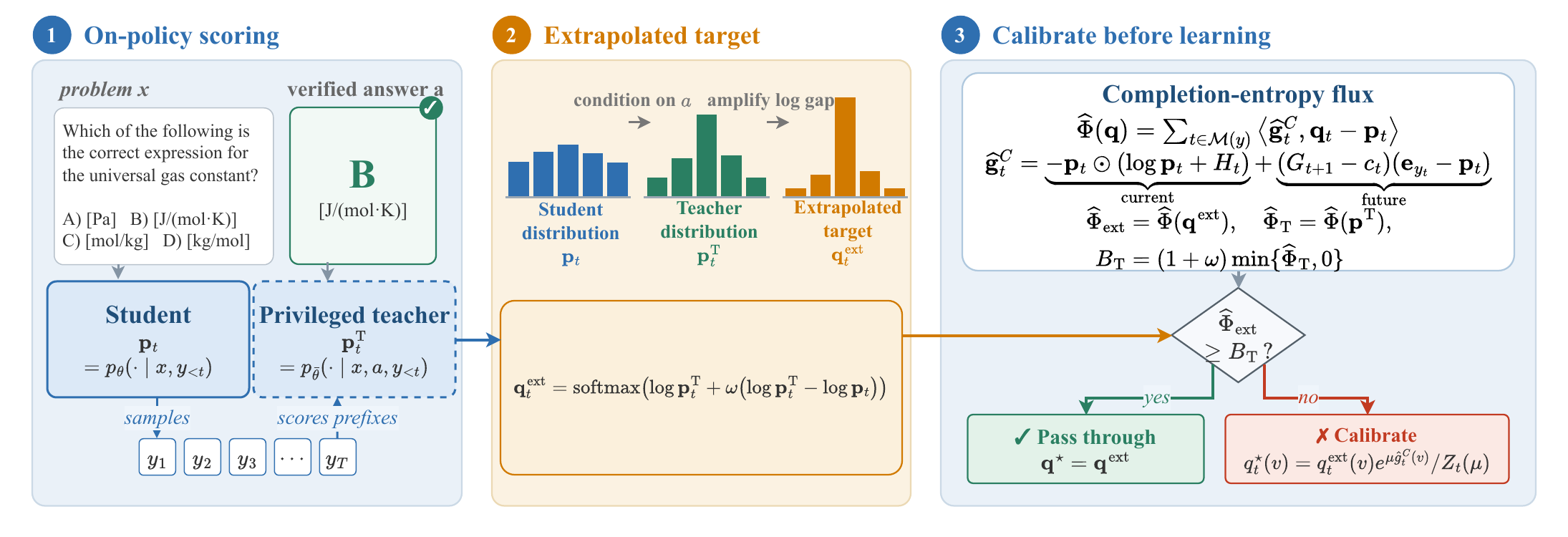}
  \caption{Overview of \method{}. The student samples a completion, and the privileged teacher evaluates the same prefixes using the verified answer. \method{} forms an extrapolated target, predicts its effect on completion entropy, and calibrates targets whose predicted entropy reduction exceeds the teacher-derived reference.}
  \label{fig:framework}
\end{figure*}

The observation in Figure~\ref{fig:motivation} motivates controlling how each
extrapolated target changes the student's completion entropy.
The entropy observed before an update describes the student's current state,
but it does not indicate whether training on a candidate target will further
suppress exploration.
\method{} therefore predicts the completion-entropy change induced by the
extrapolated target, compares it with the change induced by the ordinary
teacher target, and calibrates only targets whose predicted entropy reduction
is excessive.
Figure~\ref{fig:framework} provides an overview.

\noindent\textbf{Predicting Completion-Entropy Change.}
Let $H_t=-\sum_v p_t(v)\log p_t(v)$ be the student's entropy at position $t$.
For a sampled completion $y$, let $T(y)$ denote its number of generated
positions, including the EOS position when EOS is returned.
Figure~\ref{fig:motivation} uses mean token entropy to visualize the collapse.
For target calibration, we use the expected total entropy along the student's
own completions,
\begin{equation}
  \mathcal H_C(p_\theta)=
  \mathbb E_{y\sim p_\theta(\cdot\mid x)}
  \!\left[\sum_{t=1}^{T(y)} H_t\right],
  \label{eq:causal-entropy}
\end{equation}
the chain-rule entropy of the autoregressive completion distribution.
Because $T(y)$ is random, $\mathcal H_C$ depends on both token uncertainty and trajectory length.
This completion-level quantity captures how an update can change future
prefixes and termination, rather than only the uncertainty at the current
position.
The treatment of EOS, padding, and length-capped trajectories is detailed in
Appendix~\ref{app:implementation}.

To evaluate a target before applying the update, we predict how an FKL step
toward that target will change $\mathcal H_C$.
Let $\mathbf z_t\in\mathbb R^{|\mathcal V|}$ be the student logits, so that
$\mathbf p_t=\operatorname{softmax}(\mathbf z_t)$, and let
$\mathbf g_t^C=\nabla_{\mathbf z_t}\mathcal H_C$ be the exact completion-entropy gradient at a visited prefix.

\begin{shaded}
\begin{proposition}[First-order Completion-Entropy Change]
\label{prop:linear}
Consider an infinitesimal direct logit update induced by the detached full-vocabulary forward KL,
$\mathbf z_t^+=\mathbf z_t+\alpha(\mathbf q_t-\mathbf p_t)$.
For a fixed target $\mathbf q$,
\begin{equation}
  \begin{aligned}
  \mathcal H_C(\mathbf z^+)-\mathcal H_C(\mathbf z)
  &=\alpha\,\Phi_C(\mathbf q)+O(\alpha^2),\\
  \Phi_C(\mathbf q)
  &=\sum_{t\in\mathcal M(y)}
  \langle\mathbf g_t^C,\mathbf q_t-\mathbf p_t\rangle .
  \end{aligned}
  \label{eq:logit-response}
\end{equation}
The factor $1/|\mathcal M(y)|$ in Eq.~\ref{eq:fkl} is absorbed into the effective positive step size $\alpha$.
For fixed $\mathbf p_t$ and $\mathbf g_t^C$, $\Phi_C$ is affine in $\mathbf q$, or equivalently linear in the target displacement $\mathbf q-\mathbf p$.
The derivation is given in Appendix~\ref{app:flux-derivation}.
\end{proposition}
\end{shaded}

The exact gradient $\mathbf g_t^C$ is not available from a single sampled
completion.
For one sampled completion, let $G_{t+1}=\sum_{k>t}H_k$ be the entropy remaining after position $t$.
Following causal-entropy policy gradients and their autoregressive form \cite{kang2018pofd,huang2026autoregressive}, our single-trajectory estimator of the gradient of Eq.~\ref{eq:causal-entropy} with respect to the logits at position $t$ is
\begin{equation}
 \widehat{\mathbf g}_t^C =
 -\mathbf p_t\odot(\log \mathbf p_t+H_t)
 +(G_{t+1}-c_t)(\mathbf e_{y_t}-\mathbf p_t),
 \label{eq:causal-gradient}
\end{equation}
where $\odot$ is the elementwise product and $\mathbf e_{y_t}$ is the one-hot vector of the sampled token.
The scalar $c_t$ is a stop-gradient, position-wise leave-one-out baseline
computed from the data-parallel microbatch.
The first term is the direct effect: it differentiates the entropy at the visited prefix.
The second term is the indirect effect: raising the probability of $y_t$ also changes which later prefixes are visited, so the sampled token is credited with the entropy $G_{t+1}$ beyond it.
For a fixed action-independent baseline and uncensored on-policy sampling, averaging this estimator recovers the corresponding logit gradient.
The exact baseline and its fallback are given in
Appendix~\ref{app:implementation}.

Replacing the exact gradient in Eq.~\ref{eq:logit-response} by Eq.~\ref{eq:causal-gradient} gives the operational score
\begin{equation}
  \widehat{\Phi}(\mathbf q)=
  \sum_{t\in\mathcal M(y)}
  \left\langle\widehat{\mathbf g}_t^C,\mathbf q_t-\mathbf p_t\right\rangle .
  \label{eq:flux}
\end{equation}
A positive score predicts an entropy increase and a negative score an entropy decrease under the direct logit-space surrogate.
Because Eq.~\ref{eq:flux} models a first-order direct-logit response, we use it
to compare targets before training rather than as the exact response of the
parameter optimizer.

\noindent\textbf{Teacher-Relative Entropy Reference.}
A fixed zero threshold would reject every target predicted to reduce entropy,
including the ordinary teacher target used by OPSD.
We therefore use the teacher score as a trajectory-specific reference and
scale its negative part by the extrapolation factor:
\begin{equation}
  \begin{aligned}
  \widehat{\Phi}_{\mathrm{ext}}
  &=\widehat{\Phi}(\mathbf q^{\mathrm{ext}}),\qquad
  \widehat{\Phi}_{\mathrm T}
  =\widehat{\Phi}(\mathbf p^{\mathrm T}),\\
  B_{\mathrm T}
  &=(1+\omega)\min\{\widehat{\Phi}_{\mathrm T},0\}.
  \end{aligned}
  \label{eq:bound}
\end{equation}
Here, $\mathbf q^{\mathrm{ext}}=(\mathbf q_t^{\mathrm{ext}})_{t\in\mathcal M(y)}$ and
$\mathbf p^{\mathrm T}=(\mathbf p_t^{\mathrm T})_{t\in\mathcal M(y)}$ collect the per-position extrapolated and teacher target distributions.
When the estimated teacher direction raises entropy, $B_{\mathrm T}=0$ and the extrapolated target may not reverse its sign.
When it lowers entropy, the nominal budget permits up to $(1+\omega)$ times the teacher's estimated reduction.
The factor $(1+\omega)$ allows reward extrapolation to induce a stronger
entropy reduction than ordinary teacher matching while tying the permitted
reduction to the same trajectory and extrapolation strength.

\noindent\textbf{Calibrating Extrapolated Targets.}
\label{sec:repair}

\method{} keeps $\mathbf q^{\mathrm{ext}}$ unchanged when
$\widehat{\Phi}_{\mathrm{ext}}\geq B_{\mathrm T}$.
Otherwise, among all targets satisfying the teacher-relative reference,
\method{} selects the one closest to $\mathbf q^{\mathrm{ext}}$:
\begin{equation}
\begin{split}
  \mathbf q^{\star} = \arg\min_{\mathbf q}\;&\sum_{t\in\mathcal M(y)}
  D_{\mathrm{KL}}(\mathbf q_t\|\mathbf q_t^{\mathrm{ext}})\\
  \text{s.t. }&\widehat{\Phi}(\mathbf q)\geq B_{\mathrm T},\quad \mathbf q_t\in\Delta_{\mathcal V},
\end{split}
\label{eq:projection}
\end{equation}
The constraint is affine in $\mathbf q$, equivalently linear in $\mathbf q-\mathbf p$, so the solution has the classical exponential-tilt form of KL-constrained updates \cite{peters2010reps}:
\begin{equation}
  q_{t}^{\star}(v)
  = \frac{q_{t}^{\mathrm{ext}}(v)\,\exp(\mu\,\widehat g_{t}^C(v))}
  {\sum_{v'}q_{t}^{\mathrm{ext}}(v')\,\exp(\mu\,\widehat g_{t}^C(v'))},
  \qquad \mu\geq 0,
  \label{eq:kkt}
\end{equation}
where $v,v'$ range over the vocabulary $\mathcal V$ and $\widehat g_{t}^C(v)$ is the $v$-th component of $\widehat{\mathbf g}_t^C$.
The exponential tilt generally reweights every token: it relatively downweights tokens with more negative estimated entropy contribution and upweights those that preserve future entropy.
Because the constraint is a single trajectory-level scalar inequality, one multiplier $\mu$ is shared across all positions, so the calibration rebalances the target as a whole rather than editing tokens independently.
Since $\widehat{\Phi}(\mathbf q^{\star})$ is monotone in $\mu$, the smallest
feasible multiplier is found by bracketing and bisection
(Algorithm~\ref{alg:ecos}).
It is determined by the constraint for each trajectory rather than tuned.
All quantities reuse the forward passes that OPSD already computes: the student and teacher distributions are the tensors already formed for the distillation loss, and $\widehat{\mathbf g}^C_t$ and the two inner products are read off them in a single chunked pass over the vocabulary, adding no model forward, backward, or rollout and no extra $B\times T\times|\mathcal V|$ tensor.

\begin{algorithm}[t]
\caption{\method{} target calibration for one microbatch.}
\small
\label{alg:ecos}
\begin{algorithmic}[1]
\REQUIRE $\mathbf p,\mathbf p^{\mathrm T},\mathbf q^{\mathrm{ext}},y$, validity mask $m$, supervised mask $\mathcal M$, $\omega$
\ENSURE detached target $\mathbf q^\star$
\STATE Compute $H_{b,t}$, masked $G_{b,t+1}$, and LOO baseline $c_{b,t}$
\FOR{each trajectory $b$ with $\mathcal M_b\ne\varnothing$}
  \STATE Compute $\widehat{\mathbf g}_{b,t}^C$, $\widehat{\Phi}_{\mathrm{ext},b}$, $\widehat{\Phi}_{\mathrm T,b}$, and $B_{\mathrm T,b}$
  \IF{$\widehat{\Phi}_{\mathrm{ext},b}\geq B_{\mathrm T,b}$}
    \STATE $\mathbf q_b^\star\gets\mathbf q_b^{\mathrm{ext}}$ \COMMENT{exact pass-through}
  \ELSE
    \STATE Find the smallest feasible $\mu_b$ by bracketing and bisection
    \STATE $\log q^\star_{b,t}\gets\log q^{\mathrm{ext}}_{b,t}+\mu_b\widehat g^C_{b,t}-\log Z_{b,t}$
  \ENDIF
\ENDFOR
\RETURN $\mathbf q^\star$
\end{algorithmic}
\end{algorithm}

The trainer detaches $\mathbf q^\star$, applies Eq.~\ref{eq:fkl}, and then updates the EMA teacher.
Numerical details are provided in Appendix~\ref{app:implementation}.

\begin{shaded}
\begin{proposition}[Calibration Properties]
\label{prop:guarantee}
For a fixed estimator $\widehat{\mathbf g}^C$ and detached full-vocabulary FKL target, \method{} \textbf{(i)} returns $\mathbf q^{\mathrm{ext}}$ unchanged whenever it satisfies the teacher-relative reference; \textbf{(ii)} otherwise returns the minimum-forward-KL target satisfying the estimated affine constraint, up to solver tolerance; and \textbf{(iii)} reduces exactly to OPSD at $\omega=0$.
\end{proposition}
\end{shaded}

These properties apply to the estimated first-order response in
Eq.~\ref{eq:flux}.

\section{Experiments}

\begin{table*}[t!]
\centering
\footnotesize
\setlength{\tabcolsep}{4.5pt}
\begin{tabular}{ll cccccc cc}
\toprule
& & \multicolumn{6}{c}{On-policy self-distillation baselines} & \multicolumn{2}{c}{Reward extrapolation} \\
\cmidrule(lr){3-8}\cmidrule(lr){9-10}
Model & Task & OPSD & EOPSD & Purified & VETO & TopK & ReOPOLD & ExOPSD & \textbf{ECOS} \\
\midrule
\multirow{6}{*}{Qwen3-1.7B} & Chemistry & 65.5 & \underline{70.3} & 51.0 & 44.9 & 67.3 & 60.9 & 68.5 & \textbf{71.4} \\
 & ToolUse & 58.8 & 54.3 & 51.9 & \underline{60.8} & 55.7 & 51.2 & 58.1 & \textbf{63.2} \\
 & Biology & 45.0 & 47.8 & 41.1 & 46.7 & 48.3 & \textbf{49.4} & \underline{48.9} & \underline{48.9} \\
 & Material & 72.0 & 64.2 & 40.9 & 72.8 & 56.3 & 52.7 & \underline{73.5} & \textbf{74.2} \\
 & Physics & 43.8 & 48.3 & 50.8 & 34.6 & 27.9 & 41.7 & \underline{52.1} & \textbf{54.6} \\
\cmidrule(lr){2-10}
 & \textit{Avg.} & 57.0 & 57.0 & 47.1 & 52.0 & 51.1 & 51.2 & \underline{60.2} & \textbf{62.5} \\
\cmidrule(lr){1-10}
\multirow{6}{*}{Qwen3-4B} & Chemistry & 75.2 & 65.4 & 49.7 & 69.4 & 72.2 & 68.1 & \underline{77.6} & \textbf{78.8} \\
 & ToolUse & \textbf{65.6} & 52.2 & 59.5 & 59.5 & 55.3 & 58.1 & \underline{61.9} & \textbf{65.6} \\
 & Biology & 45.0 & 47.8 & 37.8 & 47.8 & 42.8 & 48.3 & \underline{48.9} & \textbf{50.6} \\
 & Material & 83.9 & 78.1 & 73.1 & 82.4 & 78.5 & 80.6 & \textbf{86.0} & \underline{85.7} \\
 & Physics & 59.2 & 61.2 & 53.3 & 62.5 & 52.9 & 55.6 & \underline{62.9} & \textbf{64.6} \\
\cmidrule(lr){2-10}
 & \textit{Avg.} & 65.8 & 60.9 & 54.7 & 64.3 & 60.3 & 62.1 & \underline{67.5} & \textbf{69.1} \\
\cmidrule(lr){1-10}
\multirow{6}{*}{Qwen3-8B} & Chemistry & 79.1 & 73.0 & 55.4 & 78.9 & 74.5 & 71.2 & \underline{79.4} & \textbf{80.2} \\
 & ToolUse & \underline{63.6} & 56.0 & 58.1 & 61.9 & 55.3 & 57.7 & 60.1 & \textbf{63.9} \\
 & Biology & 53.3 & 52.2 & 46.7 & 51.7 & \underline{56.7} & 51.7 & 49.4 & \textbf{57.2} \\
 & Material & \textbf{86.0} & 78.1 & 59.1 & 83.2 & 74.6 & 83.2 & 83.9 & \underline{85.7} \\
 & Physics & \underline{63.8} & 60.4 & 57.9 & \underline{63.8} & 60.8 & 62.5 & 62.9 & \textbf{64.6} \\
\cmidrule(lr){2-10}
 & \textit{Avg.} & \underline{69.2} & 63.9 & 55.4 & 67.9 & 64.4 & 65.3 & 67.1 & \textbf{70.3} \\
\bottomrule
\end{tabular}
\caption{Accuracy (\%) on five SciKnowEval and ToolUse tasks across three Qwen3 model scales. Results are averaged over three seeds under task-specific configurations. \textit{Avg.} denotes the mean across the five tasks. \textbf{Bold} and \underline{underlined} values indicate the best and second-best results in each row, respectively.}
\label{tab:main}
\end{table*}

\subsection{Experimental Setup}

\paragraph{Benchmarks, models, and metric.}
We evaluate on five tasks: four scientific-reasoning subjects from SciKnowEval \cite{feng2024sciknoweval} (Biology, Chemistry, Material, and Physics) and a ToolAlpaca-derived tool-use task \cite{tang2023toolalpaca}, denoted ToolUse, in which a completion is correct only if the tool name, argument keys and values, and call order all pass a programmatic verifier.
Each task provides verified answers, which serve both as the privileged signal $a$ for the teacher and as the ground truth for evaluation.
We use Qwen3 students at three scales (1.7B, 4B, and 8B) \cite{yang2025qwen3}, giving fifteen task--scale settings, and report accuracy.

\paragraph{Baselines.}
All methods start from the same initialization and use the same data, rollout budget, and update budget.
We first compare with OPSD \cite{zhao2026opsd} and five on-policy distillation methods without reward extrapolation: EOPD \cite{jin2026eopd}, Purified \cite{shen2026purified}, Veto \cite{jang2026veto}, TopK \cite{fu2026revisitingopd}, and REOPOLD \cite{ko2026reopold}.
Methods originally developed with an external teacher are applied in the self-distillation setting; we denote the resulting EOPD variant as EOPSD.
Our direct comparison is ExOPSD \cite{yang2026gopd}, which trains on the extrapolated target in Eq.~\ref{eq:ext-target} without entropy-aware calibration.
Under matched seeds and extrapolation strengths, ExOPSD and \method{} use the same extrapolation rule, while \method{} additionally calibrates targets predicted to reduce completion entropy too aggressively.

\paragraph{Evaluation protocol.}
For ExOPSD and \method{}, we use fixed task-specific extrapolation strengths between $0.05$ and $0.30$.
The main comparison in Table~\ref{tab:main} reports three-seed means under these configurations, while Table~\ref{tab:omega} separately evaluates four common values of $\omega$ to characterize sensitivity.
To study seed sensitivity separately, Table~\ref{tab:reliability} reports a five-seed study on Physics-1.7B and Chemistry-4B using seeds 42--46.
Within each setting, ExOPSD and \method{} use the same fixed $\omega$ ($0.05$ on Physics-1.7B and $0.06$ on Chemistry-4B).
All other baselines use the hyperparameters recommended in their papers.
Evaluation uses a fixed held-out test set for each task.
Additional training and implementation details are provided in Appendix~\ref{app:implementation}.

\subsection{Overall Performance}

Table~\ref{tab:main} evaluates \method{} across five tasks and three Qwen3 model scales.
\method{} ranks first or tied for first in twelve of the fifteen task--scale settings and remains within the top two in all fifteen.
It also achieves the highest average accuracy at every scale, reaching $62.5$, $69.1$, and $70.3$ on Qwen3-1.7B, 4B, and 8B, respectively.

Compared directly with ExOPSD, \method{} improves or matches accuracy in fourteen of the fifteen settings, with gains of up to $7.8$ points.
Its average improvements over ExOPSD are $2.3$, $1.6$, and $3.2$ points at the three model scales.
The improvement is not concentrated in one benchmark: \method{} outperforms ExOPSD at all three scales on Chemistry, ToolUse, and Physics.
On Biology, the gain grows from a tie at 1.7B to $7.8$ points at 8B, while the only decrease is $0.3$ points on Material-4B, where \method{} still ranks second overall.
These results show that entropy-aware calibration generally improves reward-extrapolated OPSD across tasks and model sizes.

\subsection{Stability across Random Seeds}

Table~\ref{tab:main} evaluates overall performance across all fifteen task--scale settings using three-seed averages.
To examine seed sensitivity more closely, we conduct a separate five-seed study on two representative settings: Physics-1.7B, where reward extrapolation is highly unstable, and Chemistry-4B, where ExOPSD already trains reliably.
This study evaluates seeds 42--46 and, within each setting, uses the same extrapolation strength for ExOPSD and \method{}.

\begin{table}[t!]
\centering
\small
\setlength{\tabcolsep}{2.5pt}
\begin{tabular}{l ccccc cc}
\toprule
& \multicolumn{5}{c}{Seed} & & \\
\cmidrule(lr){2-6}
Method & 42 & 43 & 44 & 45 & 46 & Mean$\pm$std & Worst \\
\midrule
\multicolumn{8}{l}{\textit{Physics-1.7B}} \\
OPSD & \underline{27.5} & \textbf{56.2} & 28.8 & \underline{51.2} & \textbf{60.0} & \underline{$44.8 \pm 15.5$} & \underline{27.5} \\
ExOPSD & \textbf{57.5} & 31.2 & \underline{50.0} & 38.8 & 25.0 & $40.5 \pm 13.3$ & 25.0 \\
\method{} & \textbf{57.5} & \underline{51.2} & \textbf{55.0} & \textbf{52.5} & \underline{45.0} & $\mathbf{52.2 \pm 4.7}$ & \textbf{45.0} \\
\midrule
\multicolumn{8}{l}{\textit{Chemistry-4B}} \\
OPSD & \underline{74.5} & \textbf{75.5} & \textbf{75.5} & \underline{75.5} & 74.5 & $75.1 \pm 0.5$ & \underline{74.5} \\
ExOPSD & \textbf{76.0} & \underline{75.0} & \underline{75.0} & \textbf{76.5} & \underline{75.5} & \underline{$75.6 \pm 0.7$} & \textbf{75.0} \\
\method{} & \textbf{76.0} & 74.5 & \underline{75.0} & 74.5 & \textbf{78.4} & $\mathbf{75.7 \pm 1.6}$ & \underline{74.5} \\
\bottomrule
\end{tabular}
\caption{Per-seed accuracy (\%) on Physics-1.7B and Chemistry-4B. ExOPSD and \method{} use the same extrapolation strength and random seeds within each setting. \textbf{Bold} and \underline{underlined} values indicate the best and second-best results in each column within each setting.}
\label{tab:reliability}
\end{table}

\begin{table}[t!]
\centering
\small
\setlength{\tabcolsep}{4pt}
\begin{tabular}{lcc}
\toprule
& Physics-1.7B & Chemistry-4B \\
\midrule
\multicolumn{3}{l}{\textit{(a) Entropy-flux components (accuracy \%)}} \\
\method{} (full) & $\mathbf{54.6}$ & \underline{75.2} \\
\quad w/o future-prefix term & $29.2$ & $73.5$ \\
\quad w/o teacher-relative reference & $44.6$ & $71.1$ \\
\quad w/o microbatch baseline & \underline{45.4} & $\mathbf{75.5}$ \\
\midrule
\multicolumn{3}{l}{\textit{(b) Calibration operator (mean $\pm$ std)}} \\
Exponential tilt (ours) & $\mathbf{54.6 \pm 3.1}$ & $\mathbf{75.2 \pm 0.8}$ \\
\quad clip to teacher & \underline{$49.6 \pm 5.1$} & $\mathbf{75.2 \pm 2.7}$ \\
\quad linear mix & $45.8 \pm 10.6$ & \underline{$73.5 \pm 1.8$} \\
\bottomrule
\end{tabular}
\caption{Ablations on Physics-1.7B and Chemistry-4B. (a) Entropy-flux components. (b) Calibration operators. Results report accuracy over three seeds. \textbf{Bold} and \underline{underlined} values indicate the best and second-best results within each block and setting.}
\label{tab:ablation}
\end{table}

On Physics-1.7B, \method{} raises mean accuracy from $40.5\%$ to $52.2\%$ relative to ExOPSD, reduces the standard deviation from $13.3$ to $4.7$, and lifts the worst-seed accuracy from $25.0\%$ to $45.0\%$.
Paired by seed, \method{} outperforms ExOPSD in four runs and ties it in one, with an average gain of approximately $11.8$ points.
The gain is concentrated in fragile runs: \method{} preserves the strongest ExOPSD run at $57.5\%$, while raising its three weakest runs from $31.2\%$, $38.8\%$, and $25.0\%$ to $51.2\%$, $52.5\%$, and $45.0\%$, respectively.
It also improves over OPSD in both mean accuracy ($52.2\%$ versus $44.8\%$) and worst-seed accuracy ($45.0\%$ versus $27.5\%$), showing that the added robustness does not sacrifice the benefit of extrapolation.
On Chemistry-4B, where extrapolated training is already stable, \method{} remains comparable to ExOPSD, achieving mean accuracies of $75.7\%$ and $75.6\%$, respectively, with all five runs remaining in the high-accuracy regime.
Together, these results show that calibration provides its clearest robustness gains in fragile settings while preserving performance when training is already stable.

\begin{figure*}[t!]
  \centering
  \begin{subfigure}[t]{0.175\textwidth}
    \centering
    \includegraphics[width=\linewidth,trim=2bp 2bp 2bp 16bp,clip]{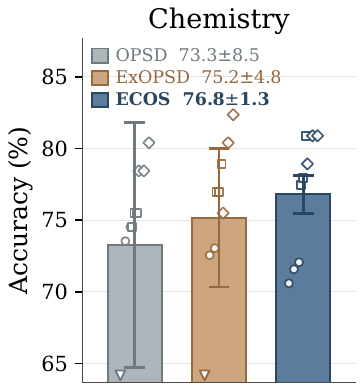}
    \caption{Chemistry.}
  \end{subfigure}\hfill
  \begin{subfigure}[t]{0.175\textwidth}
    \centering
    \includegraphics[width=\linewidth,trim=2bp 2bp 2bp 16bp,clip]{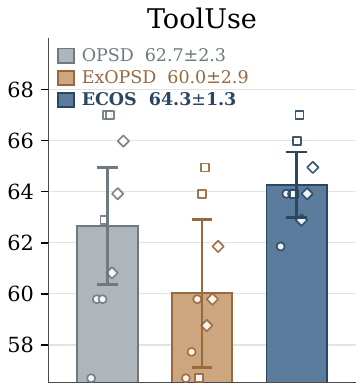}
    \caption{ToolUse.}
  \end{subfigure}\hfill
  \begin{subfigure}[t]{0.175\textwidth}
    \centering
    \includegraphics[width=\linewidth,trim=2bp 2bp 2bp 16bp,clip]{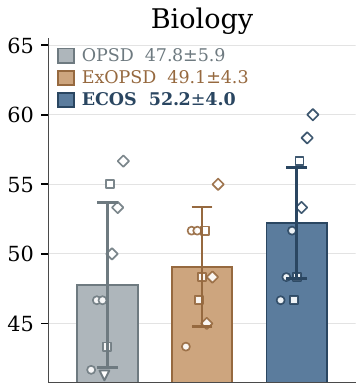}
    \caption{Biology.}
  \end{subfigure}\hfill
  \begin{subfigure}[t]{0.175\textwidth}
    \centering
    \includegraphics[width=\linewidth,trim=2bp 2bp 2bp 16bp,clip]{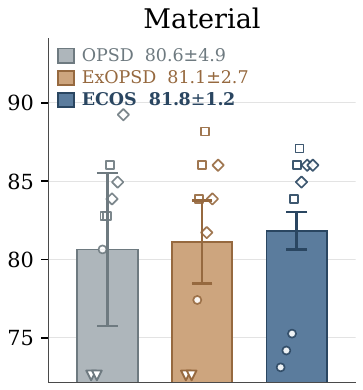}
    \caption{Material.}
  \end{subfigure}\hfill
  \begin{subfigure}[t]{0.175\textwidth}
    \centering
    \includegraphics[width=\linewidth,trim=2bp 2bp 2bp 16bp,clip]{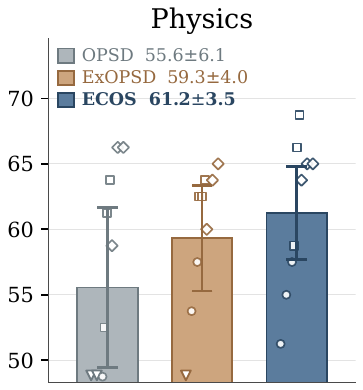}
    \caption{Physics.}
  \end{subfigure}
  \caption{Accuracy across three Qwen3 model scales and three random seeds. (a) Chemistry. (b) ToolUse. (c) Biology. (d) Material. (e) Physics. Circles, squares, and diamonds denote the 1.7B, 4B, and 8B models, respectively. Bars show the pooled mean, whiskers show one pooled within-setting standard deviation, and downward arrows indicate runs below the visible range.}
  \label{fig:reliab5}
\end{figure*}

The same pattern extends beyond the two matched settings.
Across the nine reported runs per task (three model scales $\times$ three seeds), \method{} attains the highest pooled mean and the smallest pooled within-setting standard deviation $\bar{\sigma}$ on all five tasks.
Every run below the visible range in Figure~\ref{fig:reliab5} belongs to a baseline.
The trend holds for both scientific reasoning and structured tool use, suggesting that the stability improvement is not specific to the Physics setting used to motivate exploration collapse.

\begin{table}[t!]
\centering
\small
\setlength{\tabcolsep}{5pt}
\begin{tabular}{lcc}
\toprule
Diagnostic signal & Detected $\uparrow$ & Steps before $\uparrow$ \\
\midrule
Token entropy & $6/10$ & $1.0$ \\
Maximum token probability & $0/10$ & -- \\
Teacher--student KL & $0/10$ & -- \\
Current-token effect & $9/10$ & $2.4$ \\
\midrule
Completion-level score (ours) & $\mathbf{10/10}$ & $\mathbf{3.3}$ \\
\bottomrule
\end{tabular}
\caption{Early-warning detection on ten collapsing Physics-1.7B runs. \textbf{Bold} indicates the best result in each column.}
\label{tab:indicators}
\end{table}

\subsection{Ablation Studies}

\paragraph{Entropy-flux components.}
Table~\ref{tab:ablation}(a) removes the three components of the entropy-flux estimate in turn.
Without the future-prefix term in Eq.~\ref{eq:causal-gradient}, the estimate becomes token-local and cannot account for how the current target affects later completion entropy.
Replacing the teacher-relative reference in Eq.~\ref{eq:bound} with a fixed zero threshold forbids the benign entropy reduction required for normal learning.
Removing the leave-one-out baseline increases estimation noise.
On Physics-1.7B, these variants reduce accuracy by $25.4$, $10.0$, and $9.2$ points, respectively, while their effects are smaller on the stable Chemistry-4B setting.
The especially large drop without the future-prefix term shows that predicting only the immediate token response misses the main signal in the fragile setting.
Meanwhile, removing the baseline changes Chemistry-4B by only $0.3$ points but costs $9.2$ points on Physics-1.7B, consistent with variance reduction being most important when the flux estimate is noisy.
The three components therefore determine what entropy change to predict, how much reduction to allow, and how reliably to estimate it.

\paragraph{Calibration operator.}
Table~\ref{tab:ablation}(b) keeps the same entropy-flux estimate and teacher-relative reference but replaces the exponential tilt with either a full retreat to the teacher or the smallest linear interpolation toward it.
Both settings use the same extrapolation strengths as the matched five-seed study, while the ablation results are averaged over three seeds.
On Physics-1.7B, clipping loses $5.0$ points and linear mixing loses $8.8$ points relative to the exponential tilt.
On Chemistry-4B, clipping matches the tilt, while linear mixing is $1.7$ points lower.
The variance shows the same pattern: on Physics-1.7B, the standard deviation increases from $3.1$ with the exponential tilt to $5.1$ with clipping and $10.6$ with linear mixing.
Even when clipping matches the mean on Chemistry-4B, its standard deviation is more than three times larger ($2.7$ versus $0.8$).
The exponential tilt provides the strongest and most consistent results across the fragile and stable regimes.

\subsection{Mechanism Analysis}

\paragraph{Entropy flux as an early-warning signal.}
We record each diagnostic signal in thirteen observe-only Physics-1.7B runs with reward extrapolation and no calibration.
Ten runs undergo the entropy collapse shown in Figure~\ref{fig:motivation}.
For each signal, we test whether it flags the five training steps preceding the collapse.

As shown in Table~\ref{tab:indicators}, maximum token probability and teacher--student KL never fire, while token entropy detects six runs only one step before collapse.
The current-token effect detects nine runs $2.4$ steps ahead on average.
The completion-level score detects all ten runs and provides the earliest warning, $3.3$ steps before collapse.
Compared with the current-token effect, it therefore detects one additional collapsing run and provides $0.9$ more training steps of lead time on average.
This improvement in both coverage and lead time supports the future-prefix term in Eq.~\ref{eq:causal-gradient}: completion-level entropy flux can respond before collapse becomes visible in token-level statistics.

\begin{figure}[t!]
  \centering
  \begin{subfigure}[t]{0.48\linewidth}
    \centering
    \includegraphics[width=\linewidth,trim=8bp 2bp 2bp 8bp,clip]{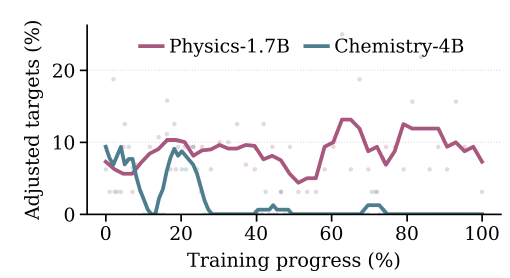}
    \caption{Adjustment rate.}
  \end{subfigure}\hfill
  \begin{subfigure}[t]{0.48\linewidth}
    \centering
    \includegraphics[width=\linewidth,trim=0bp 2bp 2bp 2bp,clip]{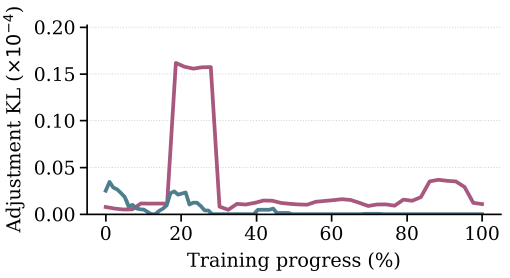}
    \caption{Adjustment magnitude.}
  \end{subfigure}
  \caption{Calibration dynamics on Physics-1.7B and Chemistry-4B. (a) Fraction of eligible targets adjusted during training. (b) Mean forward-KL magnitude of the adjustment.}
  \label{fig:repair}
\end{figure}

\paragraph{Selective calibration.}
Figure~\ref{fig:repair} shows when and how strongly \method{} adjusts extrapolated targets.
It adjusts $8.9\%$ of eligible targets on average in Physics-1.7B (up to $25\%$), compared with only $1.7\%$ in Chemistry-4B.
The adjustment magnitude is also smaller in Chemistry.
The temporal profiles differ as well: adjustments remain active throughout Physics training, whereas Chemistry interventions are concentrated early and quickly become negligible.
In Physics, the adjustment magnitude is concentrated in several brief periods rather than remaining large throughout training.
Thus, most extrapolated targets pass through unchanged, while \method{} intervenes more frequently and more strongly in the fragile setting.

\subsection{Sensitivity and Efficiency}

\begin{table}[t!]
\centering
\small
\setlength{\tabcolsep}{4.5pt}
\begin{tabular}{ll cccc}
\toprule
Model & Task & $\omega{=}0.05$ & $0.10$ & $0.15$ & $0.20$ \\
\midrule
\multirow{5}{*}{Qwen3-1.7B} & Chemistry & 58.0 & 62.6 & 63.7 & \textbf{71.4} \\
 & ToolUse & 59.8 & 59.8 & \textbf{63.2} & 59.5 \\
 & Biology & 45.6 & \textbf{48.9} & 32.2 & 41.7 \\
 & Material & 69.9 & \textbf{74.2} & 64.5 & 65.6 \\
 & Physics & \textbf{54.6} & 28.8 & 49.4 & 26.2 \\
\cmidrule(lr){1-6}
\multirow{5}{*}{Qwen3-4B} & Chemistry & \textbf{78.8} & 75.5 & 75.5 & 72.1 \\
 & ToolUse & 57.7 & \textbf{65.6} & 64.3 & 61.9 \\
 & Biology & 46.1 & \textbf{50.6} & 43.3 & 45.0 \\
 & Material & 81.0 & \textbf{85.7} & 82.8 & 81.7 \\
 & Physics & 53.3 & \textbf{64.6} & 58.3 & 59.6 \\
\cmidrule(lr){1-6}
\multirow{5}{*}{Qwen3-8B} & Chemistry & 78.4 & 78.6 & 77.5 & \textbf{80.2} \\
 & ToolUse & 61.9 & 60.5 & \textbf{63.9} & 59.8 \\
 & Biology & 46.1 & 45.8 & 51.7 & \textbf{57.2} \\
 & Material & 82.8 & \textbf{85.7} & 82.8 & 83.9 \\
 & Physics & 64.6 & \textbf{65.0} & 61.2 & 62.5 \\
\bottomrule
\end{tabular}
\caption{Accuracy (\%) of \method{} under four extrapolation strengths, averaged over three seeds. \textbf{Bold} indicates the best displayed value in each row.}
\label{tab:omega}
\end{table}

\paragraph{Sensitivity to extrapolation strength.}
Table~\ref{tab:omega} compares the common values $\omega\in\{0.05,0.10,0.15,0.20\}$.
The strongest value is task dependent and spans the full displayed range.
At 4B, $\omega=0.10$ is strongest on four of the five tasks, whereas the 8B results favor values between $0.10$ and $0.20$.
At 1.7B, it ranges from $0.05$ on Physics to $0.20$ on Chemistry.
Together, no single conservative $\omega$ resolves the cross-task trade-off: $\omega$ sets global supervision strength, while \method{} calibrates targets with excessive predicted entropy reduction.

\paragraph{Training overhead.}
All three distributions required by \method{} are already computed by the distillation trainer, so calibration requires no additional model evaluation or rollout.
In a matched 118-step measurement with Qwen3-8B, the chunked vocabulary scan adds only $1.5\%$ wall-clock time and leaves the reported peak memory unchanged at $73.5$~GB.
Because \method{} introduces neither extra trajectories nor extra model calls, this measurement isolates the cost of target calibration under the same sampling and update budgets as ExOPSD.

\section{Limitations and Broader Impact}

\method{} relies on a first-order entropy-change estimate and reliable verified answers.
Our evaluation is limited to offline, single-completion SciKnowEval and ToolUse with Qwen3 models and does not cover multi-step interactive agents \cite{wang2026urbex}; preserving exploration may be undesirable for tasks that require deterministic outputs.

\section{Conclusion}

We identify exploration collapse in reward-extrapolated OPSD, where generation entropy and completion length fall abruptly and training becomes unstable.
\method{} predicts how each extrapolated target changes completion entropy and calibrates targets that reduce exploration too aggressively relative to the teacher.
Across fifteen task--scale settings, \method{} improves task performance and cross-seed stability.
More broadly, calibrating distillation targets before parameter updates offers a lightweight safeguard against entropy collapse, and extending this principle to multi-step interactive settings is a promising direction for future work.

\bibliography{references}

\clearpage
\appendix
\section{Implementation Details}
\label{app:implementation}

\paragraph{Experimental configurations.}
For the matched five-seed study, we sample one trajectory per prompt at
temperature $1.0$ and top-$p=1.0$, use a maximum completion length of 1024,
skip the first three completion tokens in the distillation loss, and update
the EMA teacher after every optimizer step with $\rho=0.01$.
The experiments use per-device microbatches of one with four-step gradient
accumulation; the position-wise baseline pools other trajectories across
data-parallel workers and falls back to zero when no other trajectory reaches
the same position.
We retain length-capped trajectories and mark them as censored.
Exact learning rates, epochs, hardware settings, prompts, and dataset
manifests are provided in the released configurations.

\paragraph{Completion entropy and censoring.}
In Eq.~\ref{eq:causal-entropy}, $T(y)$ is the final returned generation
position.
When EOS is returned, its prediction position is included; positions after
termination and right-padding contribute nothing.
If generation reaches the length cap without EOS, the trajectory is recorded
as right-censored and the operational sum stops at the cap.

\paragraph{Leave-one-out baseline.}
For trajectory $b$, the stop-gradient baseline in
Eq.~\ref{eq:causal-gradient} is the position-wise leave-one-out mean over all
other valid trajectories in the data-parallel microbatch:
\[
c_{b,t}=
\frac{\sum_{b'\ne b}m_{b',t}G_{b',t+1}}
{\sum_{b'\ne b}m_{b',t}},
\]
where $m_{b',t}$ is the variable-length completion mask.
The baseline is not grouped by problem.
If no other trajectory reaches position $t$, the implementation sets
$c_{b,t}=0$ and logs the fallback.
At least two supported trajectories are therefore needed for leave-one-out
variance reduction, though not for the estimator to run.

\paragraph{Numerical calibration.}
The implementation uses normalized FP32 log probabilities.
The pass-through test allows a tolerance of
$10^{-6}\max(1,|B_{\mathrm T}|)$.
For a violating target, the solver initializes
$\mu_{\mathrm{lo}}=0$ and $\mu_{\mathrm{hi}}=1$, doubles
$\mu_{\mathrm{hi}}$ at most 32 times up to $2^{24}$ until the constraint is
bracketed, and returns the feasible side of a 20-step bisection interval.
It aborts rather than applying an unbracketed calibration.
Padding and unsupervised rows remain unchanged.
FP16/BF16 targets are rejected during calibration to prevent support
underflow or a mismatch with the detached-FKL update.
The resulting target is detached before applying Eq.~\ref{eq:fkl}, after
which the EMA teacher is updated.

\section{Derivation of the First-Order Entropy Flux}
\label{app:flux-derivation}

\begin{proof}[Proof of Proposition~\ref{prop:linear}]
At a supervised position $t$, the detached forward KL can be written as
\[
D_{\mathrm{KL}}(\mathbf q_t\|\mathbf p_t)
=
\sum_{v\in\mathcal V}
q_t(v)\bigl(\log q_t(v)-\log p_t(v)\bigr).
\]
Because $\mathbf q_t$ is detached and
$\mathbf p_t=\operatorname{softmax}(\mathbf z_t)$, differentiating with
respect to the logits gives
\[
\nabla_{\mathbf z_t}
D_{\mathrm{KL}}(\mathbf q_t\|\mathbf p_t)
=
\mathbf p_t-\mathbf q_t.
\]
Therefore, a gradient-descent step of size $\eta>0$ on
Eq.~\ref{eq:fkl} updates the logits as
\[
\mathbf z_t^+
=
\mathbf z_t
-\frac{\eta}{|\mathcal M(y)|}(\mathbf p_t-\mathbf q_t)
=
\mathbf z_t+\alpha(\mathbf q_t-\mathbf p_t),
\]
where $\alpha=\eta/|\mathcal M(y)|$.

Assume that $\mathcal H_C$ is twice continuously differentiable in a
neighborhood of the current logits at the visited prefixes.
Let
$\Delta\mathbf z_t=\alpha(\mathbf q_t-\mathbf p_t)$.
A first-order Taylor expansion then gives
\[
\begin{aligned}
\mathcal H_C(\mathbf z+\Delta\mathbf z)-\mathcal H_C(\mathbf z)
&=
\sum_{t\in\mathcal M(y)}
\left\langle
\nabla_{\mathbf z_t}\mathcal H_C,
\Delta\mathbf z_t
\right\rangle
+O(\alpha^2)\\
&=
\alpha
\sum_{t\in\mathcal M(y)}
\left\langle
\mathbf g_t^C,
\mathbf q_t-\mathbf p_t
\right\rangle
+O(\alpha^2),
\end{aligned}
\]
which is Eq.~\ref{eq:logit-response}.
Finally, for fixed $\mathbf p_t$ and $\mathbf g_t^C$,
\[
\Phi_C(\mathbf q)
=
\sum_{t\in\mathcal M(y)}
\langle\mathbf g_t^C,\mathbf q_t\rangle
-
\sum_{t\in\mathcal M(y)}
\langle\mathbf g_t^C,\mathbf p_t\rangle,
\]
so $\Phi_C$ is affine in $\mathbf q$ and linear in the displacement
$\mathbf q-\mathbf p$.
\end{proof}

\end{document}